%% file: main.tex
\ifdefined\pdftexversion
  \pdfoutput=1
\fi
\PassOptionsToPackage{activate=false}{microtype}
\documentclass[10pt, logo, onecolumn, copyright]{nv}

\input{preamble}

\title{StreamRender-H3: Interactive Coding Worlds with Real-time Streaming Diffusion Render}

\author{%
\parbox{\linewidth}{%
\centering
\vspace{-2pt}
{\bfseries\fontsize{9.6pt}{13.5pt}\selectfont
Yanzuo~Lu\textsuperscript{1,2},\quad Tian~Ye\textsuperscript{1},\quad Yitong~Li\textsuperscript{1},\quad Shuchen~Xue\textsuperscript{1},\par
Haozhe~Liu\textsuperscript{1},\quad Jiankang~Deng\textsuperscript{2},\quad Song~Han\textsuperscript{1},\quad Enze~Xie\textsuperscript{1}\par}
\vspace{2mm}
{\normalsize \textsuperscript{1}NVIDIA Research, Efficient AI Team \& Singapore Lab\quad \textsuperscript{2}MVP Lab, Imperial College London \par}
\vspace{0.1em}
{\normalsize
\href{\projecturl}{\raisebox{-0.35em}{\includegraphics[height=1.5em]{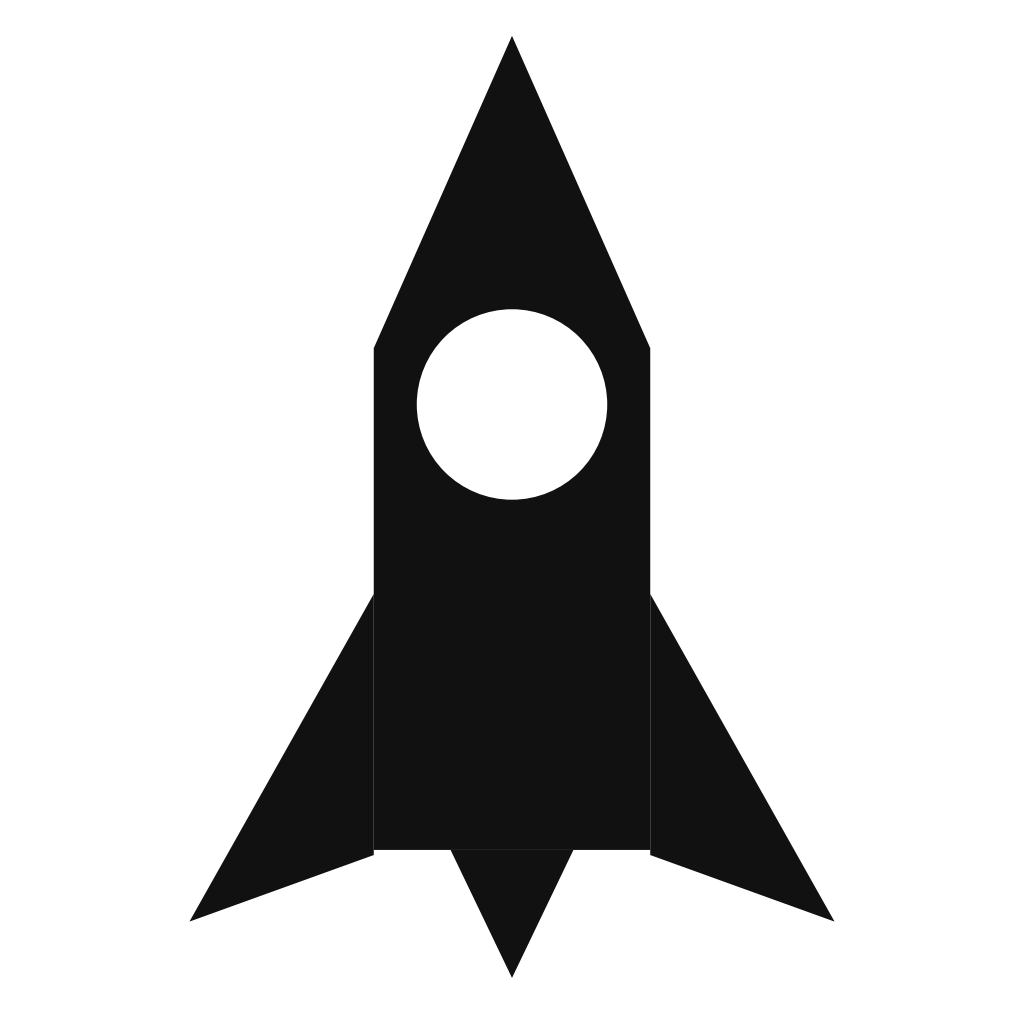}}\kern0.3em Project Page}\quad
\href{\codeurl}{\raisebox{-0.35em}{\includegraphics[height=1.2em,trim=256 223 256 249,clip]{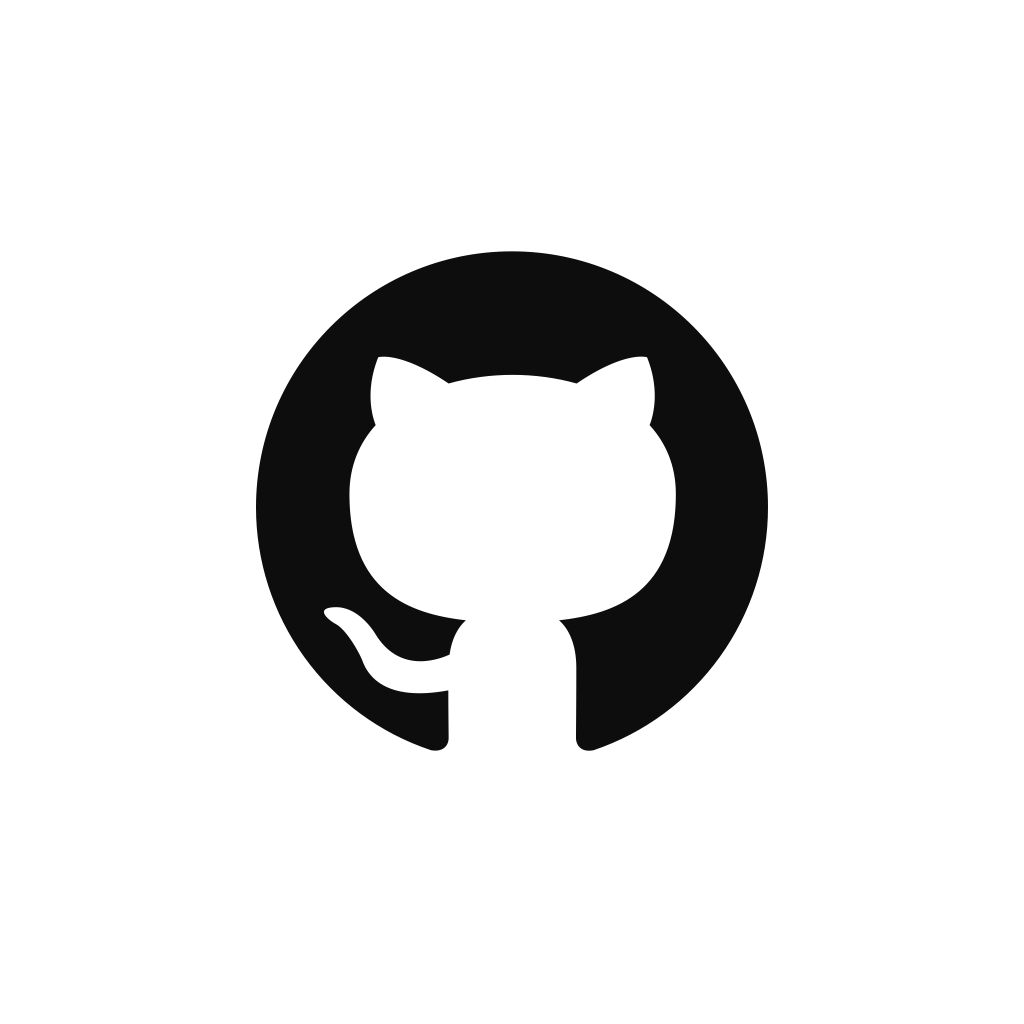}}\kern0.3em GitHub}\par}
}}

\begin{abstract}
Interactive worlds must maintain deterministic state transitions under user input while synthesizing coherent, photorealistic video in real time. Purely neural world models offer flexible visual appearance, while struggling with exact geometry, physics, and persistent map consistency over long play sessions. Conventional game engines enforce executable rules and reliable state, though visual fidelity still relies on bespoke 3D assets and shaders. We present \ours, a real-time interactive rendering framework that decouples world simulation from visual synthesis across a flat semantic map interface. A code game engine maintains maps, physics, collisions, and camera poses, sending semantic maps for every frame to a streaming video diffusion renderer fine-tuned from MiniMax-H3 Ref2VA. Visual appearance is controlled independently through a single opening reference image and a structured text prompt held fixed throughout the session. For real-time streaming generation, the renderer denoises each chunk bidirectionally inside a sliding window containing a persistent sink and recent history. We pre-train the model with teacher forcing, Resampling Forcing, and three-branch guidance fitting over text and semantic inputs, then apply streaming distribution matching distillation (DMD) with short-span native bidirectional critics so the deployed generator produces each chunk in two denoising steps. To remove decoding bottlenecks, we build Fast Causal H3 VAE through an automated coding-agent loop and kernel optimization, decoding two latent frames at 720p in 23.8\,ms on one NVIDIA GB200 GPU, a 13.7$\times$ speedup over the released decoder at 33.04\,dB PSNR. Served on Sol-Engine across eight GB200 GPUs with static-context KV caching, AdaLN projection caching, and Blackwell-tuned FlashAttention-4, the two-step diffusion renderer reaches 218\,ms per streaming step, achieving a 3.67$\times$ speedup over the PyTorch baseline. We validate \ours on a racing scenario at $1344\times768$ resolution and 24\,fps, where one model renders 20 continuous one-minute drives across diverse tracks, lighting styles, and car liveries purely from semantic streams.
\end{abstract}
\let\reportabstract\theabstract
\long\gdef\theabstract{\vspace*{-16pt}\noindent\textbf{Abstract:} \reportabstract}
\let\reportabscontent\abscontent
\renewcommand{\abscontent}{%
  \vspace*{-16pt}%
  \noindent\begin{minipage}{\linewidth}
    \centering
    \includegraphics[width=\linewidth]{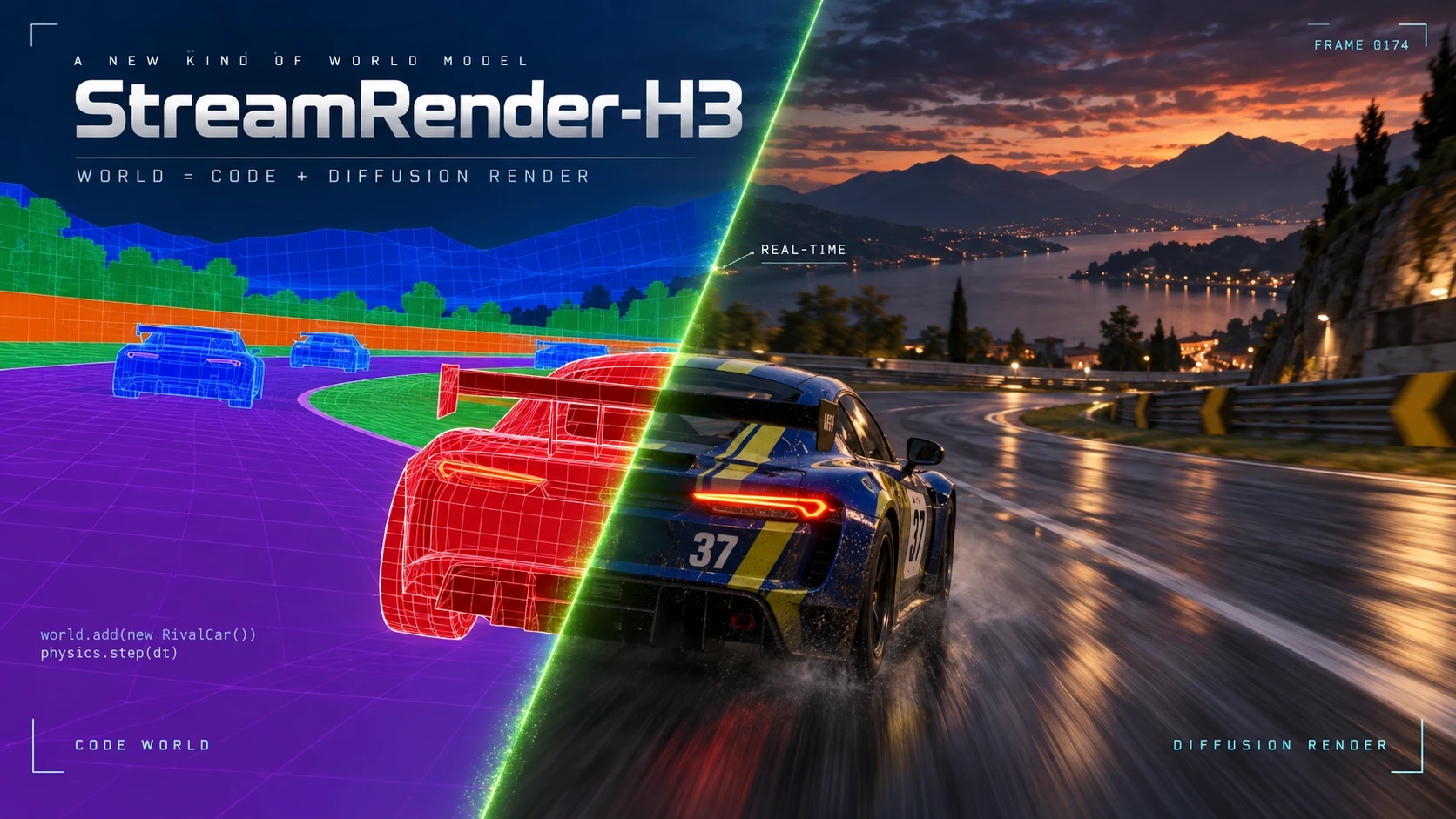}
    \captionof{figure}{\textbf{Decoupling world logic from visual rendering in \ours.} A code game engine maintains deterministic state, physics, and maps, streaming semantic frames that a two-step video diffusion model renders photorealistically.}
    \label{fig:teaser}
  \end{minipage}\par
  \vspace{23pt}%
  \reportabscontent}

\begin{document}
\maketitle
\suppressfloats[t]
\input{sections/intro}
\input{sections/related_work}
\input{sections/architecture}
\input{sections/renderer}
\input{sections/vae}
\input{sections/inference}
\input{sections/results}
\input{sections/limitations}

\section*{Acknowledgements}
We thank the teams and projects supporting \ours. Sol-Engine~\cite{li2026sol} provides our multi-GPU inference stack, while SoL-Pi~\cite{nvidia2026solpi} served as our primary coding agent across data, training, and evaluation. NVIDIA DLSS~5~\cite{nvidia2026nvidia} pioneered real-time neural game rendering, MiniMax~\cite{minimax2026minimaxh3} released the open H3 Ref2VA and VAE weights, LynnReal-Omni~\cite{mao2026lynnrealomni} introduced the streaming window and guidance fitting extended here, LongLive~\cite{yang2025longlivea} inspired our sink and DMD design, and Humanize~\cite{humanize2026humanize} and KDA~\cite{nvidia2026kernel} drove automated Fast Causal H3 VAE kernel synthesis.

\bibliography{refs}
\bibliographystyle{plainnat}

\end{document}

%% file: preamble.tex
\usepackage{times}

\usepackage[square,sort,comma,numbers]{natbib}  
\usepackage{subcaption}
\usepackage{wrapfig}
\usepackage{float}
\usepackage{amsmath,amssymb,bm}
\usepackage{booktabs,multirow,makecell,tabularx,colortbl}
\usepackage{graphicx}
\usepackage{adjustbox}
\usepackage{xspace}
\usepackage{pifont}
\usepackage{placeins}

\makeatletter
\renewcommand{\paragraph}{\@startsection{paragraph}{4}{\z@}{3pt plus 1pt minus 0.5pt}{-0.75em}{\normalfont\normalsize\bfseries}}
\makeatother
\titlespacing*{\section}{0pt}{10pt plus 2pt minus 1pt}{4pt plus 1pt}
\titlespacing*{\subsection}{0pt}{8pt plus 1.5pt minus 1pt}{3pt plus 1pt}
\definecolor{nvidiagreen}{HTML}{76B900}
\definecolor{nvgreen}{HTML}{76B900}
\definecolor{nvgreendark}{HTML}{3F6A1A}
\definecolor{oursrow}{HTML}{EFF5E6}
\definecolor{catgray}{gray}{0.92}
\definecolor{rowgray}{gray}{0.94}
\definecolor{todored}{HTML}{C62828}

\hypersetup{colorlinks,linkcolor=nvgreendark,citecolor=nvgreendark,urlcolor=nvgreendark}
\usepackage[capitalise,nameinlink]{cleveref}
\crefname{section}{Sec.}{Secs.}
\Crefname{section}{Section}{Sections}
\crefname{table}{Tab.}{Tabs.}
\crefname{figure}{Fig.}{Figs.}
\crefname{equation}{Eq.}{Eqs.}
\crefname{appendix}{App.}{Apps.}

\newcommand{\ours}{StreamRender-H3\xspace}

\newcommand{\projecturl}{https://nvlabs.github.io/Sana/Sol-Engine/StreamRender-H3/}
\newcommand{\codeurl}{https://github.com/NVlabs/Sana/tree/sol-engine/models/streamrender_h3}
\newcommand{\videourl}{https://huggingface.co/datasets/Efficient-Large-Model/Sana-assets/resolve/main/Sol-Engine/StreamRender-H3/blog-assets}

\newcommand{\cnone}{\varnothing}
\newcommand{\ctext}{\mathrm{T}}
\newcommand{\cts}{\mathrm{TS}}
\newcommand{\sg}{\operatorname{sg}}

\newcommand{\best}[1]{\textbf{#1}}
\newcommand{\second}[1]{\underline{#1}}
\newcommand{\fittedtabular}[3]{%
  \setlength{\tabcolsep}{0pt}%
  \sbox0{\begin{tabular}{#1}#3\end{tabular}}%
  \setlength{\tabcolsep}{\dimexpr(\linewidth-\wd0)/(2*#2)\relax}%
  \begin{tabular}{#1}#3\end{tabular}}

\newif\ifdraft\draftfalse

\makeatletter
\DeclareRobustCommand\onedot{\futurelet\@let@token\@onedot}
\def\@onedot{\ifx\@let@token.\else.\null\fi\xspace}

\makeatother

%% file: sections/intro.tex
\section{Introduction}
\label{sec:intro}

Interactive virtual environments impose complementary demands on simulation logic and visual synthesis. World logic governs spatial layout, rigid-body physics, collision rules, agent dynamics, and camera trajectories. These quantities require explicit, queryable, and reproducible state so that revisiting a location returns identical geometry and identical player inputs reproduce identical motion. Visual rendering instead determines surface materials, illumination, weather, and artistic style. Traditional 3D game engines satisfy the state requirement through executable code, though photorealistic visual quality still relies on costly asset authoring, custom shaders, and complex rendering pipelines.

Generative world models~\cite{bruce2024genie,alonso2024diffusion,valevski2025diffusion,he2025matrixgame} invert this division by predicting pixel frames directly from player actions with neural networks. Although such models synthesize rich visual appearance without hand-crafted assets, absorbing physics and geometry into neural weights introduces state drift, imprecise collisions, and spatial inconsistency over long play sessions. NVIDIA DLSS~5~\cite{nvidia2026nvidia} instead augments a game engine in real time by taking color buffers and motion vectors to synthesize photorealistic lighting and surface materials anchored directly to 3D engine geometry.

\begin{figure}[t]
\centering
\includegraphics[width=\linewidth]{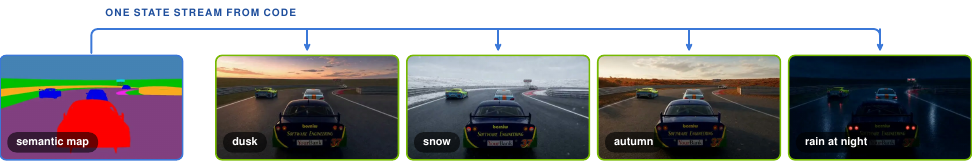}
\caption{\textbf{Appearance decoupling under an identical state stream.} The same semantic stream from the code game engine (left) is rendered four times (right). Each render starts from its own opening reference image, which sets the lighting and weather.}
\label{fig:looks}
\end{figure}

We introduce \ours, a real-time interactive rendering system that pushes this separation between world simulation and visual synthesis further (\cref{fig:teaser}). Rather than passing textured color buffers from a 3D renderer, a Code Game Engine streams only a flat semantic map for every frame to a Streaming Diffusion Renderer. Since semantic maps convey layout, silhouettes, motion, and camera trajectories without appearance, the renderer generates each frame's look from scratch, so changing the opening image and prompt restyles the drive (\cref{fig:looks}).

Building an interactive renderer around a large video diffusion model poses intertwined modeling and systems challenges. The generator must adhere tightly to an incoming semantic stream without multiplying inference passes, remain temporally stable across full one-minute autoregressive rollouts in only two denoising steps for each chunk, and fit both Diffusion Transformer (DiT) inference and Variational Autoencoder (VAE) decoding inside real-time playback budgets. We address these requirements across architecture, training, causal decoding, and multi-GPU serving:
\begin{itemize}[leftmargin=*,itemsep=2pt,topsep=2pt]
\item \textbf{Semantic-interface rendering architecture.} We decouple deterministic game simulation from streaming video synthesis across flat semantic streams and static opening conditions so either side swaps independently (\cref{sec:arch}).
\item \textbf{Two-step streaming diffusion renderer.} Fine-tuned from MiniMax-H3 Ref2VA~\cite{minimax2026minimaxh3}, our renderer pairs sink-and-history sliding windows, prefix caching, Resampling Forcing~\cite{guo2025endtoend}, and three-branch guidance fitting over text and semantic inputs with streaming Distribution Matching Distillation (DMD) using short-span native bidirectional critics to generate each chunk in two denoising steps without ground-truth long training videos (\cref{sec:renderer}).
\item \textbf{Fast Causal H3 VAE.} Starting from the offline 2.42B H3 VAE decoder, an automated agent loop with kernel synthesis~\cite{nvidia2026kernel,humanize2026humanize} prunes to 24 layers and 1.62B parameters, removes spatial and temporal overlap via shifted windows and causal Key-Value (KV) caching, resolves register-token darkening, and decodes two 720p latents in 23.8\,ms on one NVIDIA GB200 GPU, achieving a 13.7$\times$ speedup at 33.04\,dB Peak Signal-to-Noise Ratio (PSNR) (\cref{sec:vae}).
\item \textbf{Real-time serving on Sol-Engine.} Combining eight-GPU Ulysses context parallelism~\cite{jacobs2024system} on GB200 with static-context KV caching, Adaptive Layer Normalization (AdaLN) projection caching, tuned FlashAttention-4~\cite{zadouri2026flashattention4}, metadata reuse, and persistent KV buffers, the Sol-Engine~\cite{li2026sol} serving stack cuts two-step DiT latency from 799.7\,ms to 218\,ms, a 3.67$\times$ gain (\cref{sec:inference}).
\end{itemize}

%% file: sections/related_work.tex
\section{Related Work}
\label{sec:related}

\paragraph{Interactive world models and neural game engines.}
A growing line of research trains generative video models to act directly as interactive simulators conditioned on user actions. Early interactive environments~\cite{bruce2024genie,alonso2024diffusion,valevski2025diffusion} demonstrated playable dynamics in platformers, Atari, and DOOM, motivating open-world interactive video generation~\cite{che2025gamegenx,yu2025gamefactory,feng2025matrix,li2025hunyuangamecraft} and position papers advocating generative video as the core of next-generation game engines~\cite{yu2026position}. Subsequent systems target real-time streaming and minute-long stability via foundation world platforms~\cite{nvidia2025cosmos}, distilled autoregressive generators~\cite{he2025matrixgame}, hybrid linear attention~\cite{zhu2026sanawm}, and explicit spatial memory~\cite{xiao2025worldmem}. Despite rapid progress, purely neural simulators must absorb geometry, collisions, and game rules implicitly inside neural weights, leaving them prone to physical errors and drift during extended play. \ours adopts a complementary split by keeping maps, physics, and rules inside an explicit code engine while delegating visual rendering to streaming video diffusion.

\paragraph{Structure-conditioned video synthesis and neural rendering.}
Conditioning diffusion models on explicit spatial structure gained broad adoption in images with ControlNet~\cite{zhang2023adding} and extended to video through depth- and structure-guided synthesis~\cite{esser2023structure}. More recent world-to-world transfer and multimodal controllable generators~\cite{nvidia2025cosmostransfer1,gao2025longvie} translate dense geometric or semantic simulation streams into photorealistic video, while interactive motion-controlled and streaming rerendering methods~\cite{shin2026motionstream,lyu2026dit} bring structural control toward real-time latency. In gaming, NVIDIA DLSS~5~\cite{nvidia2026nvidia} pioneers real-time neural rendering over engine color and motion buffers to enhance lighting and materials. \ours enforces a stricter boundary by passing only flat class semantic maps without color buffers, allowing full restyling from one reference image and prompt while keeping strict alignment in real time.

\paragraph{Real-time streaming video diffusion, distillation, and fast decoding.}
Deploying video diffusion interactively requires collapsing both denoising steps and temporal lookahead. Distribution matching distillation~\cite{yin2024onestep,yin2024improved} enables few-step synthesis by aligning student and teacher score distributions. Autoregressive distillation methods~\cite{yin2025slowa,huang2025selfa,zhu2026causal,liu2025rolling} expose the generator to its own rollout errors during training, mitigating the exposure bias seen in teacher-forced models~\cite{song2025historyguided}. To preserve visual identity across long streams, streaming architectures combine attention or frame sinks~\cite{xiao2024efficient,yang2025longlivea} with self-resampling~\cite{guo2025endtoend} and guidance fitting~\cite{mao2026lynnrealomni}. On the systems side, efficient video serving pairs compact backbones~\cite{chen2026sanavideo} and lightweight preview decoders such as Tiny AutoEncoder (TAE)~\cite{boerbohan2025taehv} with sequence parallelism~\cite{jacobs2024system}, Blackwell attention kernels~\cite{zadouri2026flashattention4}, and agent-assisted serving frameworks~\cite{li2026sol,nvidia2026kernel,humanize2026humanize}. Sol-Engine~\cite{li2026sol} composes training-free acceleration techniques through cooperating agents, and Sol-H3~\cite{li2026solh3} applies it to MiniMax-H3 with a cross-resolution two-stage schedule and recursively self-improved kernels, generating clips faster than real time on eight GB200 GPUs. \ours targets interactive streaming rather than clip generation and unifies these pieces into a two-step streaming renderer, a pruned causal H3 VAE decoder that preserves fine texture detail, and an eight-GPU Sol-Engine serving stack meeting our 24\,fps real-time interactive chunk budget.

%% file: sections/architecture.tex
\section{System Architecture and Problem Formulation}
\label{sec:arch}

\ours factorizes an interactive world into a deterministic Code Game Engine that evolves world state and a Streaming Diffusion Renderer that synthesizes photorealistic frames. Throughout this report we use a racing game purely as a concrete example, and both the interface and the renderer are independent of racing-specific rules.

\subsection{Decoupled World Logic and Visual Rendering}
\label{sec:engine}

At discrete simulation step $t$, let $s_t$ denote the programmatic state of the virtual world and $a_t$ denote the player's control input. The Code Game Engine advances the world through a deterministic transition function and projects the scene from the active camera into a structured layout map,
\begin{equation}
s_{t+1} = \mathcal{E}(s_t, a_t), \qquad m_t = \mathcal{P}(s_t),
\label{eq:engine}
\end{equation}
where $\mathcal{E}$ executes game logic and $\mathcal{P}$ rasterizes the intermediate layout observation $m_t$. In our racing demonstration, the engine is a browser-based three.js simulator maintaining maps, physics, and state projection explicitly.

\paragraph{Maps.}
A map defines scene geometry, object placement, and semantic class assignments across the track surface, curbs, barriers, and surrounding scenery. Because every geometric entity lives in code, spatial coordinates remain directly queryable at any time and returning to a previous location reproduces the exact same scene layout.

\paragraph{Physics and rules.}
Physics and game rules govern rigid-body dynamics, player input responses, collision resolution, and agent behavior. Stepping $\mathcal{E}$ at a fixed time step ensures deterministic replay, enabling scripted AI drivers to record reproducible training sessions without human operators across all vehicles in our racing corpus.

\paragraph{State projection.}
At every simulation step, the engine applies $a_t$, updates all entity poses and camera extrinsics, and renders $m_t = \mathcal{P}(s_t)$ from the active viewpoint. Since photorealistic appearance belongs entirely to the video model, $\mathcal{P}$ requires no lighting, textures, or shading and needs only geometrically accurate class labels at every pixel.

\subsection{Semantic Map Interface}
\label{sec:state}

\begin{figure}[t]
\centering
\includegraphics[width=\linewidth]{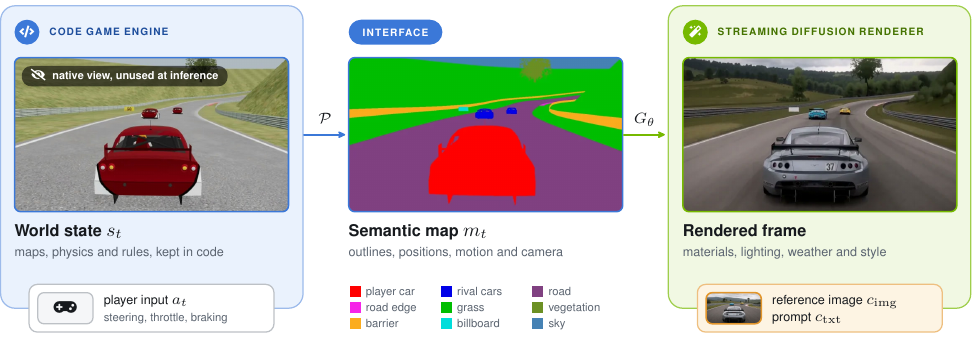}
\caption{\textbf{The semantic map interface between simulation and rendering.} The native engine view is unused at inference, while the flat 13-class semantic map directly anchors the photorealistic frame synthesized by \ours.}
\label{fig:interface}
\end{figure}

An effective bridge between $\mathcal{E}$ and the visual renderer must preserve all structural quantities governed by world logic, including object outlines, positions, motion, and camera pose, while removing surface albedo, lighting, and material texture. Depth maps, edge maps, and low-fidelity color buffers partially meet this goal, whereas flat semantic maps assign every pixel of $m_t$ one fixed RGB class color with zero surface shading or texture (\cref{fig:interface}).

This representation brings practical benefits in both decoupling and portability. Removing appearance from $m_t$ guarantees complete style decoupling so identical trajectories render under arbitrary lighting and materials, while inexpensive flat rasterization lets any engine outputting the same palette drive the renderer without retraining. In our racing scenario, $m_t$ covers 13 fixed semantic classes across road, road edge, terrain, grass, vegetation, rock, barrier, building, grandstand, billboard, sky, the player's car, and rival cars using one shared palette across training and inference.

Our renderer builds on MiniMax-H3 Ref2VA~\cite{minimax2026minimaxh3}, a unified audio-video diffusion transformer conditioned on text prompts, reference images, and reference videos. The semantic map sequence enters as a reference video whose latents align temporally one-to-one with output video latents to anchor layout and motion in every synthesized frame.

\subsection{Real-Time Closed-Loop Interaction}
\label{sec:loop}

\begin{figure}[t]
\centering
\includegraphics[width=\linewidth]{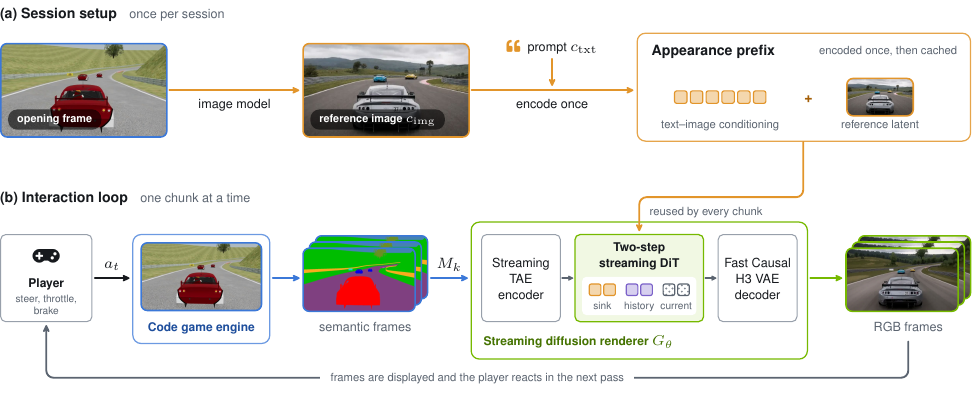}
\caption{\textbf{Closed-loop session setup and interactive streaming cycle.} Static appearance conditions are encoded once at startup, and every streaming iteration turns incoming player inputs and semantic chunks into real-time RGB video frames.}
\label{fig:loop}
\end{figure}

Unlike offline video generation, interactive rendering cannot look ahead at future player inputs and must return newly synthesized frames within human reaction latencies. \ours therefore runs as a pipelined closed loop operating over short temporal chunks so the player observes the current chunk while the next chunk is generated (\cref{fig:loop}).

Each session begins with a one-time setup phase followed by an ongoing chunk loop. During setup, the engine draws the opening frame, an image generation model redraws it into a photorealistic reference image $c_{\mathrm{img}}$, and both $c_{\mathrm{img}}$ and the session prompt $c_{\mathrm{txt}}$ are encoded once and retained throughout the session (\cref{sec:appearance}). During active play, iteration $k$ executes five steps. The player supplies control input $a_t$ such as steering, throttle, or braking via keyboard or controller. The engine applies $a_t$ at its next physics step to advance $s_{t+1} = \mathcal{E}(s_t, a_t)$ and rasterizes semantic frames $m_t = \mathcal{P}(s_t)$ at the target video frame rate. Once a full chunk of semantic frames $M_k$ arrives, the streaming renderer $G_\theta$ synthesizes the corresponding latent chunk $\hat{X}_k$ in two denoising steps conditioned on $(c_{\mathrm{img}}, c_{\mathrm{txt}}, M_k)$ and past context $H_k$, and the causal VAE decodes $\hat{X}_k$ into RGB frames for immediate on-screen display to the player.

Let $T_{\mathrm{chunk}}$ denote the playback duration of a single chunk, which equals 333\,ms for an 8-frame chunk at 24\,fps. Sustained real-time play requires the combined processing latency of semantic reference encoding, two-step denoising, and causal decoding to stay below chunk playback duration,
\begin{equation}
T_{\mathrm{enc}} + T_{\mathrm{DiT}} + T_{\mathrm{VAE}} < T_{\mathrm{chunk}}.
\label{eq:realtime}
\end{equation}
Since the engine and renderer exchange only the semantic stream and static session conditions, either subsystem swaps independently, and \cref{sec:vae,sec:inference} detail how our causal VAE and Sol-Engine stack meet \cref{eq:realtime}.

%% file: sections/renderer.tex
\section{Streaming Diffusion Renderer}
\label{sec:renderer}

The Streaming Diffusion Renderer translates incoming semantic frames into photorealistic video conditioned on static session inputs. We fine-tune MiniMax-H3 Ref2VA~\cite{minimax2026minimaxh3} across three training stages consisting of teacher forcing, Resampling Forcing paired with multi-branch guidance fitting (\cref{sec:context,sec:guidance}), and two-step streaming distribution matching distillation (\cref{sec:dmd}). \cref{sec:appearance} first explains appearance conditioning and construction of the racing training corpus. Throughout data preparation, training, and evaluation, development was orchestrated at scale with SoL-Pi~\cite{nvidia2026solpi}.

\subsection{Appearance Conditioning and Training Corpus}
\label{sec:appearance}

Because semantic maps convey geometry and motion without surface appearance, the same road class can represent dry sunlit asphalt or wet tarmac at dusk, and the same vehicle class can carry arbitrary colors and liveries. To keep visual appearance consistent throughout an interactive session, the renderer conditions on a photorealistic opening reference image $c_{\mathrm{img}}$ and a structured text prompt $c_{\mathrm{txt}}$ encoded once at startup and held fixed across the drive.

\begin{figure}[t]
\centering
\includegraphics[width=\linewidth]{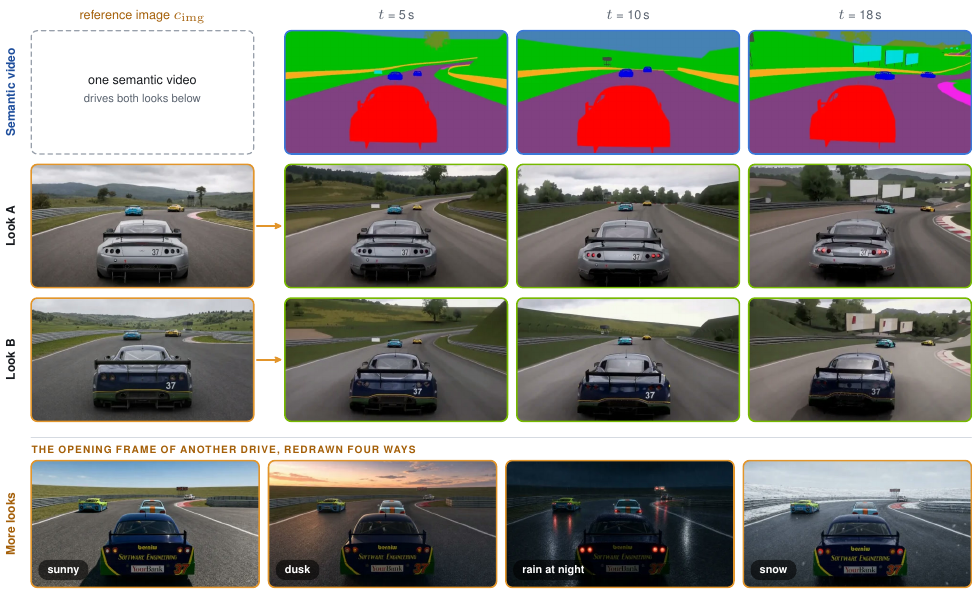}
\caption{\textbf{Style control through static session conditions.} Replacing only the opening photorealistic reference image $c_{\mathrm{img}}$ and session prompt $c_{\mathrm{txt}}$ renders an identical semantic stream across distinct weather, lighting, and material styles.}
\label{fig:appearance}
\end{figure}

\paragraph{Reference image.}
During setup, an image generation model redraws the opening engine frame into a photorealistic picture $c_{\mathrm{img}}$ that keeps exact camera geometry, track layout, and entity placement while defining materials, markings, weather, and lighting. Since $c_{\mathrm{img}}$ aligns pixel for pixel with the opening semantic frame $m_0$, each semantic class receives a concrete visual anchor, and changing the image prompt restyles the same drive (\cref{fig:appearance}).

\paragraph{Session prompt.}
The text prompt $c_{\mathrm{txt}}$ follows the MiniMax-H3 template by listing the main scene subjects, namely the player car, rival cars, and track environment, and assigning control roles explicitly. Surface appearance follows $c_{\mathrm{img}}$, whereas silhouettes, motion, and camera trajectories follow the semantic reference video, while the prompt maps each semantic color to its object class and specifies overall lighting, visual style, and acoustic ambiance.

\begin{figure}[t]
\centering
\includegraphics[width=\linewidth]{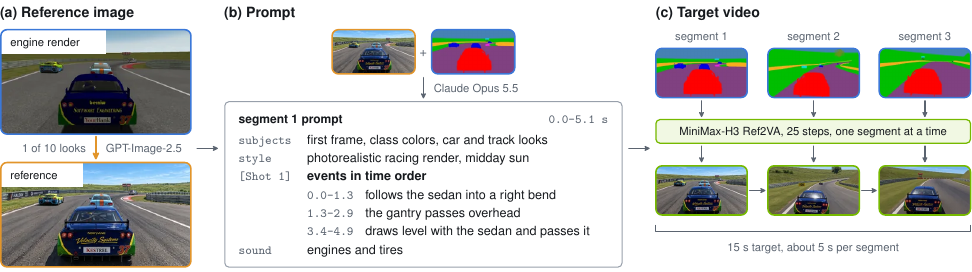}
\caption{\textbf{Paired training clip synthesis pipeline.} An agent inspects the engine render and semantic video, creates a lighting-controlled reference image with GPT-Image-2.5, writes segment prompts, and chains three 5\,s MiniMax-H3 targets.}
\label{fig:data}
\end{figure}

\paragraph{Training corpus construction.}
In our racing scenario, the paired pre-training corpus contains 10,000 clips lasting roughly 15\,s each, sampled from about 5,100 AI-driven races across 39 road, dirt, and oval circuits with 0 to 15 rival vehicles under a chase camera. For each clip, the engine records its native render and 13-class semantic stream at $1344\times768$ and 24\,fps, from which three conditions and a photorealistic target are built (\cref{fig:data}).

A Claude Opus~5.5 agent inspects both the engine render and semantic video, calls GPT-Image-2.5 to redraw the opening frame into a photorealistic racing screenshot, and writes one timestamped MiniMax-H3 prompt for each target segment narrating maneuvers such as corner entries and overtakes alongside subject appearance, lighting, and sound. GPT-Image-2.5 preserves camera pose, road geometry, car scales and positions, rival colors, and the player car's livery colors and race number, adding fine detail such as grandstand spectators only inside matching semantic regions without inserting new cars. The 10,000 clips cycle uniformly across 10 lighting presets with 1,000 clips each, covering clear midday sun, early morning sun, golden hour, sunset, blue hour, overcast sky, broken clouds, summer haze, morning mist, and storm clouds with a sunbeam. Native MiniMax-H3 Ref2VA then generates the photorealistic target from $c_{\mathrm{img}}$, $c_{\mathrm{txt}}$, and the semantic video in 25 denoising steps, chaining three consecutive 5\,s segments from each preceding final frame since single 15\,s native generations drift from the semantic stream and reference image after 5\,s.

Pre-training (\cref{sec:context,sec:guidance}) supervises on these 10,000 15\,s targets, whereas distillation (\cref{sec:dmd}) trains with score critics on 5,000 separate 60\,s drives paired with semantic, reference image, and timeline inputs.

\subsection{Windowed Streaming Context, Prefix Caching, and Resampling Forcing}
\label{sec:context}

\begin{figure}[t]
\centering
\includegraphics[width=\linewidth]{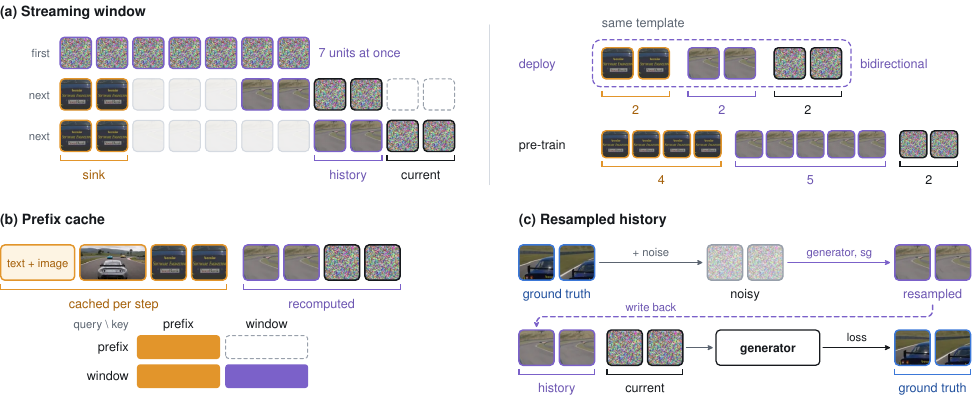}
\caption{\textbf{Streaming window layout, prefix caching, and history self-resampling.} Deployment narrows the pre-training window and masks static prefix tokens for timestep caching, while Resampling Forcing feeds resampled chunks back.}
\label{fig:context}
\end{figure}

To sustain object identity and smooth motion across continuous streams, \ours follows the windowed bidirectional streaming formulation of LynnReal-Omni~\cite{mao2026lynnrealomni} (\cref{fig:context}a). Each newly generated chunk of $C$ scheduling units, where every unit holds one or two native video latent frames, is denoised inside a single window alongside a persistent sink of $S$ opening units that anchors scene identity~\cite{xiao2024efficient,yang2025longlivea} and a recent history buffer of $W$ preceding units that carries local motion across chunk boundaries. Attention inside every window remains bidirectional, and every continuation window maps onto the same relative position template so late windows appear identical to early ones. Pre-training adopts a wider window with $S=4$, $W=5$, and $C=2$ under dense attention to stabilize long context conditioning, whereas distillation and deployment narrow the window to $S=2$, $W=2$, and $C=2$ with a 7-unit bootstrap window so the first continuation starts with a populated sink and full recent history buffer.

\paragraph{Prefix caching.}
After the opening window finishes, the text and image conditioning tokens, reference image $c_{\mathrm{img}}$, and sink tokens remain unchanged for the rest of the session. We therefore split every continuation window into a static prefix and a moving dynamic region covering recent history $W$ and current chunk $C$, enforcing an asymmetric attention mask in which the static prefix attends only to itself while the dynamic region attends to the full window (\cref{fig:context}b). At inference, static-prefix keys and values are evaluated once for each denoising timestep and reused across all later chunks (\cref{sec:inference}). During DMD (\cref{sec:dmd}), the generator trains with this exact mask while recomputing the prefix under live weights to remove any discrepancy between training and deployment inference.

\paragraph{Teacher forcing and Resampling Forcing.}
Pre-training adapts MiniMax-H3 Ref2VA with rank-128 Low-Rank Adaptation (LoRA)~\cite{hu2021lora} across two multi-step diffusion stages. Teacher forcing first samples one window from each clip and populates sink and history tokens directly from ground-truth latents. Because teacher forcing never exposes the model to its own prediction errors, autoregressive inference accumulates drift along extended streams.

To close this exposure gap, the second stage integrates the self-resampling mechanism of Resampling Forcing~\cite{guo2025endtoend} into our bidirectional windowed generator (\cref{fig:context}c). Every training clip unrolls sequentially along consecutive windows, and each stream draws a resampling noise level $t_s$ from a shifted logit-normal distribution. At window $k$, ground-truth chunk $X_k$ is corrupted to $X_k^{(t_s)}$ and denoised once without gradients to form resampled history
\begin{equation}
\tilde{X}_k \;=\; \sg\!\Bigl(G_\theta\bigl(X_k^{(t_s)},\, t_s \mid c_{\mathrm{img}},\, c_{\mathrm{txt}},\, M_k,\, \tilde{H}_k\bigr)\Bigr),
\label{eq:rf}
\end{equation}
which writes into history buffer $\tilde{H}_{k+1}$ for subsequent windows. The diffusion loss on window $k$ supervises the current chunk against $X_k$ under resampled history $\tilde{H}_k$, teaching recovery from self-introduced rollout drift.

\subsection{Multi-Branch Structure Guidance Fitting}
\label{sec:guidance}

The released MiniMax-H3 checkpoint is guidance-distilled for single forward sampling, though tight alignment to semantic video requires explicit guidance on both text and structural conditions. Standard multi-condition Classifier-Free Guidance (CFG) over text and semantic inputs would triple forward passes on every denoising step.

\begin{figure}[t]
\centering
\includegraphics[width=\linewidth]{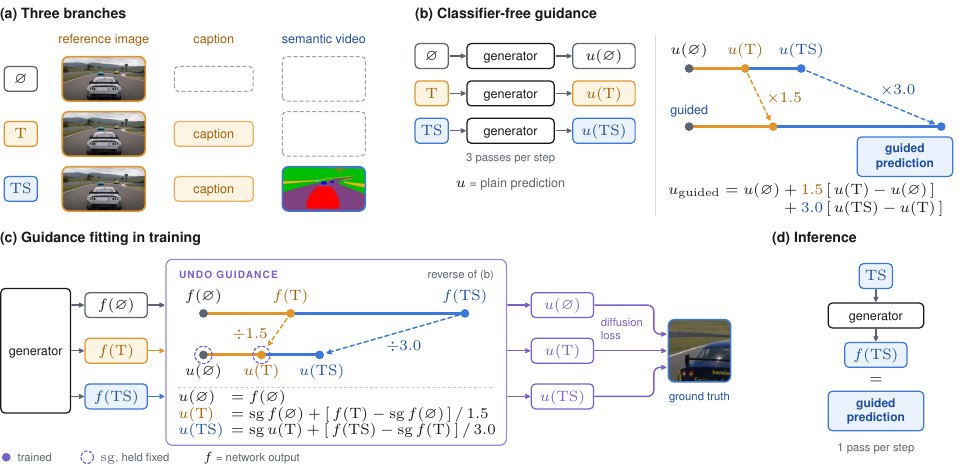}
\caption{\textbf{Three-branch structure guidance fitting compared with LynnReal-Omni.} Inverting sequential CFG with stop-gradient anchors during training folds both text and semantic guidance into a single forward pass of $f(\cts)$ at inference.}
\label{fig:guidance}
\end{figure}

Extending the two-branch caption guidance fitting of LynnReal-Omni~\cite{mao2026lynnrealomni}, we introduce a three-branch conditioning chain (\cref{fig:guidance}). Branch $\cnone$ removes both caption and semantic video, branch $\ctext$ adds the caption, and branch $\cts$ includes both caption and semantic video, while $c_{\mathrm{img}}$ and streaming history remain active in every branch. Starting from unguided conditional predictions $u(\cnone)$, $u(\ctext)$, and $u(\cts)$, sequential CFG scales the caption increment by $w_\ctext$ and the semantic structure increment by $w_\mathrm{S}$,
\begin{equation}
u_{\mathrm{guided}} \;=\; u(\cnone) \;+\; w_\ctext\,\bigl[u(\ctext)-u(\cnone)\bigr] \;+\; w_\mathrm{S}\,\bigl[u(\cts)-u(\ctext)\bigr],
\label{eq:cfg}
\end{equation}
using $w_\ctext=1.5$ and $w_\mathrm{S}=3.0$ in our racing model. Guidance fitting inverts \cref{eq:cfg} during training by treating raw outputs $f(\cnone)$, $f(\ctext)$, and $f(\cts)$ as guided predictions and recovering unguided outputs via stop-gradient anchors,
\begin{equation}
\begin{aligned}
u(\cnone) &= f(\cnone),\\
u(\ctext) &= \sg f(\cnone) + \frac{f(\ctext)-\sg f(\cnone)}{w_\ctext} \;=\; \tfrac{1}{3}\bigl[\,2 f(\ctext)+\sg f(\cnone)\bigr],\\
u(\cts) &= \sg u(\ctext) + \frac{f(\cts)-\sg f(\ctext)}{w_\mathrm{S}} \;=\; \tfrac{1}{3}\bigl[\,f(\cts)+\sg f(\ctext)+\sg f(\cnone)\bigr],
\end{aligned}
\label{eq:gf}
\end{equation}
where the closed forms on the right substitute $w_\ctext=1.5$ and $w_\mathrm{S}=3.0$. All three branches are supervised jointly against ground truth $X_k$ under the diffusion objective,
\begin{equation}
\mathcal{L}_{\mathrm{GF}}(\theta) \;=\; \lambda_{\cnone}\,\mathcal{L}_{\mathrm{diff}}\bigl(u(\cnone), X_k\bigr) \;+\; \lambda_{\ctext}\,\mathcal{L}_{\mathrm{diff}}\bigl(u(\ctext), X_k\bigr) \;+\; \lambda_{\cts}\,\mathcal{L}_{\mathrm{diff}}\bigl(u(\cts), X_k\bigr),
\label{eq:gf-loss}
\end{equation}
with branch weights $\lambda_{\cnone}=0.1$, $\lambda_{\ctext}=0.5$, and $\lambda_{\cts}=1.0$. At convergence, each $u$ matches its unguided conditional expectation, so one forward pass of $f(\cts)$ yields $u_{\mathrm{guided}}$ directly. Placing the stronger scale on the semantic branch keeps road boundaries, vehicle silhouettes, and camera motion locked to the engine state. Because guidance fitting trains jointly with Resampling Forcing during pre-training, inference adds zero extra branches.

\subsection{Two-Step Streaming DMD with Short-Span Timeline Critics}
\label{sec:dmd}

\begin{figure}[t]
\centering
\includegraphics[width=\linewidth]{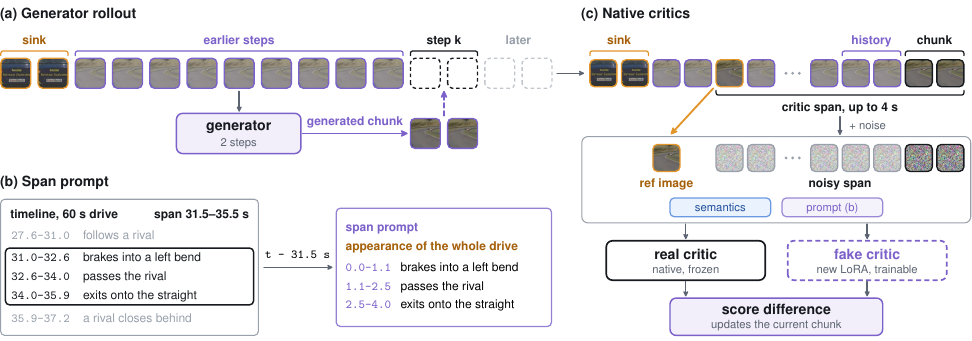}
\caption{\textbf{Streaming DMD with short-span native critics.} The student rolls out two-step chunks with prefix caching while frozen real and LoRA fake native critics score re-noised spans up to 4\,s using timeline-sliced prompts and update only the current chunk.}
\label{fig:dmd}
\end{figure}

Even with guidance folded into one pass, the pre-trained renderer still samples each chunk in 16 denoising steps, which exceeds interactive playback budgets. We therefore apply streaming DMD~\cite{yin2024onestep,yin2024improved} to compress generation to two denoising steps for every chunk while training directly on the student's autoregressive rollouts (\cref{fig:dmd}).

\paragraph{Two-step streaming rollouts.}
During distillation, the student $G_\theta$ runs on the deployed window with $S=2$, $W=2$, $C=2$, a 7-unit bootstrap window, and the prefix-cache attention mask of \cref{sec:context}. Every chunk is produced in two denoising steps, moving from pure noise to an intermediate noise level and then to a clean latent chunk, and written back into the stream history without propagating gradients into earlier chunks. Following Self Forcing~\cite{huang2025selfa} and the streaming long tuning of LongLive~\cite{yang2025longlivea}, training streams unroll one chunk at a time across the first 30\,s of the 5,000 drives of 60\,s without targets, continuously exposing the student to history from earlier parameter steps.

\begin{table}[t]
\centering
\caption{\textbf{Renderer configuration across pre-training and streaming distillation.} Both phases adapt MiniMax-H3 Ref2VA with rank-128 LoRA adapters at $1344\times768$ resolution and 24\,fps across our recorded AI-driven racing corpus.}
\label{tab:renderer-config}
\small
\renewcommand{\arraystretch}{1.15}
\fittedtabular{lll}{3}{%
\toprule
\textbf{Setting} & \textbf{Pre-training (TF and RF)} & \textbf{Streaming Distillation (DMD)} \\
\midrule
Training corpus & 10,000 paired 15\,s clips with H3 targets & 5,000 drives of 60\,s, first 30\,s unrolled \\
Window layout $(S, W, C)$ & $(4, 5, 2)$ scheduling units & $(2, 2, 2)$ units with 7-unit bootstrap \\
Intra-window attention & Dense bidirectional & Asymmetric prefix-cache mask \\
History source & Ground truth in TF, self-resampled in RF & Student rollout with stop-gradient \\
Guidance fitting $(w_\ctext, w_\mathrm{S})$ & Student at $(1.5, 3.0)$, weights $(0.1, 0.5, 1.0)$ & Fake critic at $(3.0, 4.0)$, weights $(0.1, 0.5, 1.0)$ \\
Supervision scope & Current chunk $C$ & Fake on full $\le 29$-latent span, student on $C$ \\
Critic and prompts & Paired segment prompts & Native Ref2VA critics with timeline prompts \\
Denoising steps per chunk & 16 steps & 2 steps \\
\bottomrule
}
\end{table}

\paragraph{Short-span native bidirectional critics.}
To supervise extended rollouts without 60\,s ground-truth videos, we pair a frozen real critic $s_{\mathrm{real}}$ and a trainable fake critic $s_{\mathrm{fake}}$, both instantiated from native bidirectional MiniMax-H3 Ref2VA. At step $k$, both critics score a continuous rollout span $\hat{X}_{k-L:k}$ ending at $\hat{X}_k$ up to 29 latent frames, or roughly 4\,s, conditioned on the span's opening frame as image reference and its aligned semantic video segment.

Because the released MiniMax-H3 model is already guidance-distilled, the frozen real critic runs in a single pass with no adapters. The fake critic starts from the same released weights with a fresh rank-128 LoRA adapter~\cite{hu2021lora} and tracks the student distribution across the full span via three-branch guidance fitting (\cref{eq:gf,eq:gf-loss}) at scales $w_\ctext=3.0$ and $w_\mathrm{S}=4.0$, scoring with its unguided output $u(\cts)$. After re-noising the span to diffusion timestep $t$, the student updates strictly through the score difference on the current chunk $\hat{X}_k$,
\begin{equation}
\nabla_\theta \mathcal{L}_{\mathrm{DMD}} \;=\; \mathbb{E}_{t,\,\epsilon}\!\left[\Bigl(s_{\mathrm{fake}}\bigl(\hat{X}_{k-L:k}^{(t)}, t\bigr) - s_{\mathrm{real}}\bigl(\hat{X}_{k-L:k}^{(t)}, t\bigr)\Bigr)_{k}\,\frac{\partial \hat{X}_k}{\partial \theta}\right],
\label{eq:dmd}
\end{equation}
while $s_{\mathrm{fake}}$ trains over the entire span $\hat{X}_{k-L:k}$ to preserve accurate local score estimation across recent context.

\paragraph{Timeline-sliced critic prompts.}
Since the native critics score arbitrary 4\,s spans drawn across a 30\,s drive, a static drive-wide caption fails to anchor local motion. Without timestamped span actions, the bidirectional critic cannot determine where the span's opening image sits along the semantic video and can synthesize reversed motion, while omitting vehicle livery details causes player-car color drift. We therefore annotate every 60\,s drive once with a structured timeline authored by a GPT-6.1~Sol agent. Given the semantic video, quarter-second engine telemetry recording player speed, acceleration, and yaw rate, car positions and sizes in the semantic map, the enhanced opening frame, and an earlier general drive prompt, the agent writes global track and car appearance descriptions, driving phases lasting 2 to 10\,s, timestamped events lasting 0.3 to 2.5\,s, and half-second scene states. For every critic span, overlapping phases, boundary states, and enclosed events are sliced and shifted to the span's local clock to form a dedicated MiniMax-H3 prompt, while the streaming student keeps its single static session prompt so prefix caching remains valid (\cref{tab:renderer-config}).

%% file: sections/vae.tex
\section{Fast Causal H3 VAE}
\label{sec:vae}

Interactive rendering requires decoding every newly denoised latent chunk into RGB pixels immediately without waiting for future chunks. Although the released MiniMax-H3 VAE decoder offers high image fidelity, it was engineered strictly for offline video. Its 36-layer Transformer contains 2.42B parameters and performs redundant computation across both space and time. Spatial tiling divides each frame into 256-pixel tiles overlapping by at least 64 pixels, decoding 28 tiles at 720p and computing each pixel roughly twice. Overlapping temporal chunking decodes five latent frames, or 17 video frames, jointly with two future lookahead latent frames, waiting on unavailable latents and computing each latent frame 1.4 times. That offline pipeline requires roughly 870\,ms for each five-latent block at 720p, corresponding to 326\,ms scaled to two latent frames on one GB200 GPU in \cref{tab:vae}. Lightweight streaming decoders such as TAE~\cite{boerbohan2025taehv} decode two latent frames in 10.2\,ms, though in our runs TAE drops to 27.11\,dB PSNR against full H3 VAE, retains only 80\% high-frequency detail, and shows temporal flicker on grass, foliage, and asphalt.

To bridge this gap between latency and visual fidelity, we construct Fast Causal H3 VAE, a strictly causal 1.62B streaming decoder developed through an automated coding-agent loop (\cref{sec:vae-agent}). The subsections below present its causal architecture, distillation objective and long-stream brightness fix, and runtime kernel optimizations.

\subsection{Causal Spatiotemporal Reformulation and Layer Pruning}
\label{sec:vae-arch}

Starting from the released 36-layer H3 VAE weights, layers are pruned greedily without retraining by dropping at each depth the layer with the smallest reconstruction PSNR cost while measuring latency. Keeping 24 layers at indices 0 to 17, 19 to 21, 31, 32, and 35 brings parameter count to 1.62B and meets our 50\,ms target at 720p and 540p.

\begin{figure}[t]
\centering
\includegraphics[width=\linewidth]{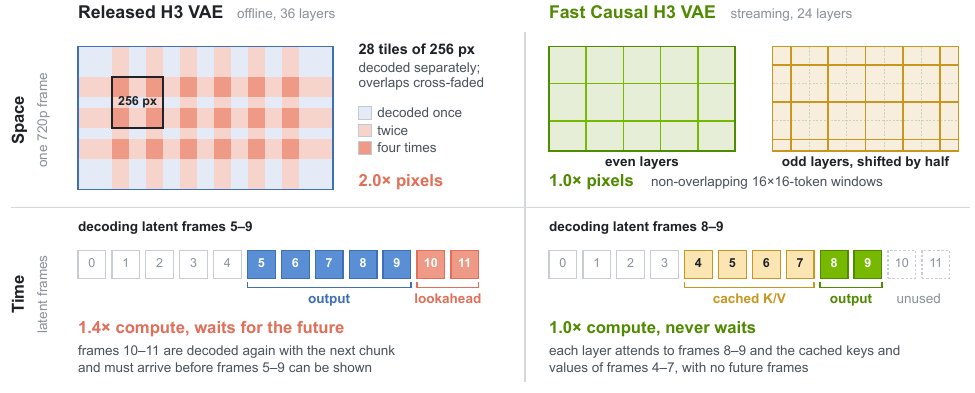}
\caption{\textbf{Released H3 VAE compared with Fast Causal H3 VAE.} Top: the released decoder splits a 720p frame into 28 overlapping 256-pixel tiles and decodes about twice the pixels, while Fast Causal H3 VAE uses non-overlapping $16\times16$-token windows shifted by half a window on odd layers. Bottom: the released decoder processes five latent frames together with two lookahead frames, while Fast Causal H3 VAE decodes two latent frames on each call and reads cached keys and values from the previous four.}
\label{fig:vae-overlap}
\end{figure}

We then remove both temporal and spatial overlap so every latent frame and pixel is processed exactly once (\cref{fig:vae-overlap}). Along time, matching the DiT emission cadence of two or three latent frames, the decoder consumes two latent frames on every call. Each layer attends to the current two latent frames and cached keys and values from the previous four latent frames, supplying roughly 0.7\,s of past context with zero future lookahead. Every call outputs eight RGB frames, while any latent frame starting a native five-latent block still yields one RGB frame so the native 17-frame cadence across five latent frames stays preserved. Across space, overlapping 256-pixel tiling and seam blending are replaced by non-overlapping $16\times16$-token windows covering the same 256-pixel span, shifted by half a window on alternating layers~\cite{liu2021swin} to exchange boundary context with relative spatial positional encodings within each window. In non-causal reference mode before training, the rewritten decoder matches the released H3 VAE within $2\times10^{-5}$.

\subsection{Distillation Objective and Long-Stream Clock Invariance}
\label{sec:vae-distill}

\paragraph{Causal distillation.}
The pruned causal decoder is distilled to match the full offline H3 VAE output on identical latents using the exact streaming code executed at deployment. Training runs on clips spanning three five-latent blocks, or 51 RGB frames cropped to $384\times384$, so the student encounters block boundaries under both empty and full KV caches. The training objective combines L1 reconstruction, Learned Perceptual Image Patch Similarity (LPIPS)~\cite{zhang2018unreasonable}, temporal frame differences, and edge fidelity,
\begin{equation}
\mathcal{L}_{\mathrm{VAE}} \;=\; \mathcal{L}_1 \;+\; \mathcal{L}_{\mathrm{LPIPS}} \;+\; \mathcal{L}_{\mathrm{diff}} \;+\; 0.1\,\mathcal{L}_{\mathrm{edge}},
\label{eq:vae-loss}
\end{equation}
where $\mathcal{L}_{\mathrm{diff}}$ triples its weight across latent chunk boundaries to eliminate seam flicker. We train on eight GPUs with AdamW~\cite{loshchilov2019decoupled} starting at learning rate $2\times10^{-5}$ and following a cosine decay to $10^{-6}$ across the final 3,500 steps, stopping at step 6,000 when the last 500 steps improve evaluation PSNR by only 0.06\,dB. Perturbing any future latent frame leaves all earlier decoded pixels identical bit for bit, confirming strict causality of the streaming decoder.

\begin{table}[t]
\centering
\caption{\textbf{Video VAE decoder comparison on one NVIDIA GB200 GPU.} Latency measures two latent frames, scaling the five-latent released H3 VAE to two while TAE decodes one at a time, and quality averages three $768\times1344$ streaming cases.}
\label{tab:vae}
\small
\renewcommand{\arraystretch}{1.15}
\fittedtabular{lcccccc}{7}{%
\toprule
\multirow{2}{*}[-0.6ex]{\textbf{Decoder}} & \multirow{2}{*}[-0.6ex]{\textbf{Params}} & \multicolumn{2}{c}{\textbf{Latency (ms)}$\downarrow$} & \multirow{2}{*}[-0.6ex]{\textbf{PSNR (dB)}$\uparrow$} & \multirow{2}{*}[-0.6ex]{\textbf{LPIPS}$\downarrow$} & \multirow{2}{*}[-0.6ex]{\textbf{High-freq.\ detail}$\uparrow$} \\
\cmidrule(lr){3-4}
 & & \textbf{720p} & \textbf{540p} & & & \\
\midrule
H3 VAE (released, offline) & 2.42B & 326 & 179 & -- & -- & 1.00 \\
\midrule
TAE~\cite{boerbohan2025taehv} & 9.9M & \best{10.2} & \best{9.8} & 27.11 & 0.153 & 0.80 \\
\rowcolor{oursrow}\textbf{Fast Causal H3 VAE} & 1.62B & \second{23.8} & \second{13.3} & \best{33.04} & \best{0.056} & \best{0.93} \\
\bottomrule
}
\end{table}

\begin{figure}[t]
\centering
\includegraphics[width=\linewidth]{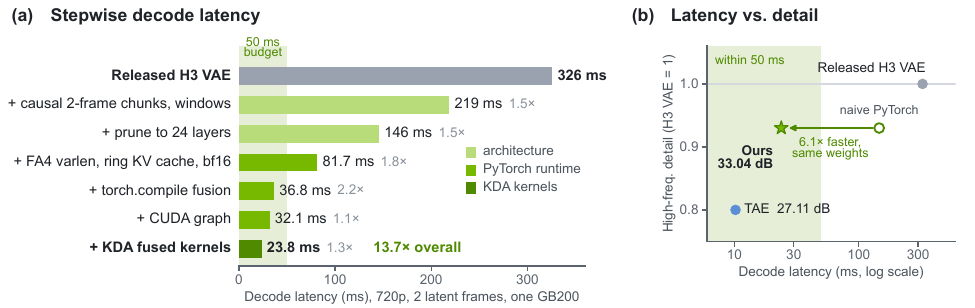}
\caption{\textbf{Fast Causal H3 VAE latency and quality.} (a) Cumulative architectural, PyTorch, and KDA optimizations reduce 720p decode latency for two latent frames from 326\,ms to 23.8\,ms on one GB200, a 13.7$\times$ speedup. Gray numbers give the speedup over the previous step. (b) High-frequency detail relative to the released H3 VAE against decode latency, labeled with PSNR against the released decoder. Runtime optimizations match naive PyTorch output to 64--71\,dB PSNR, so both share one quality level.}
\label{fig:vae-steps}
\end{figure}

\paragraph{Resolving register-token darkening over long streams.}
The H3 VAE maintains four register tokens and one class token that attend across the full frame and are rebuilt for every chunk without caching. Leaving these five global tokens unpositioned is harmless in the offline decoder because every five-latent block decodes independently starting from time index 0. In the causal decoder, cached keys retain their absolute stream indices, so unpositioned global tokens caused attention scores to drift with absolute time. Beyond the 10-latent training horizon, the opening RGB frame of every five-latent block darkened by roughly 20 gray levels, an artifact hidden in clip-averaged PSNR while immediately visible during playback. Assigning the five global tokens their current chunk time makes attention depend strictly on relative time, keeping brightness error under two gray levels at stream clocks starting at 0, 100, and 1000.

\subsection{Runtime Optimization and Automated Kernel Synthesis}
\label{sec:vae-opt}

\begin{figure}[t]
\centering
\includegraphics[width=\linewidth,trim=16bp 14bp 16bp 18bp,clip]{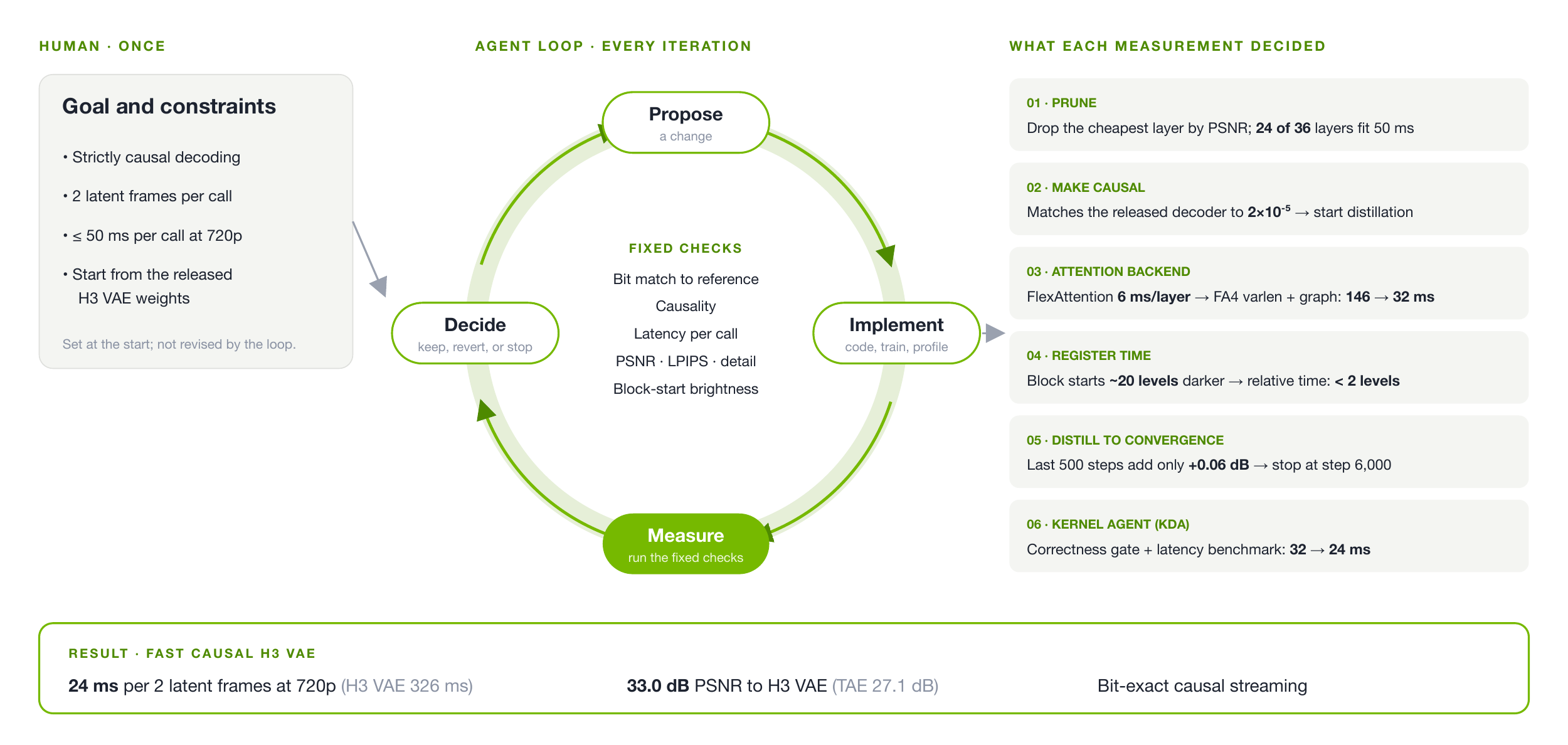}
\caption{\textbf{Automated agent loop used to build Fast Causal H3 VAE.} After setting the objective and constraints once, each iteration proposes, implements, and verifies each change under fixed accuracy, causality, brightness, and latency gates.}
\label{fig:vae-loop}
\end{figure}

\begin{figure}[t]
\centering
\includegraphics[width=\linewidth]{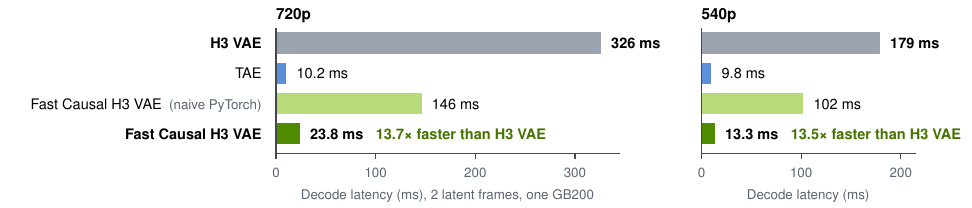}
\caption{\textbf{Decode latency for two latent frames on one GB200 at 720p and 540p.} The comparison covers the released offline H3 VAE, lightweight TAE, naive PyTorch Fast Causal H3 VAE, and kernel-optimized Fast Causal H3 VAE. H3 VAE decodes five latent frames per call and its latency is scaled to two, while TAE decodes one latent frame per call.}
\label{fig:vae-latency}
\end{figure}

\paragraph{PyTorch execution optimizations.}
Executed naively in PyTorch, the 24-layer causal decoder takes 146\,ms for two latent frames at 720p, nearly three times our 50\,ms budget. Profiling reveals that matrix multiplications consume only about 15\,ms, whereas 36\,ms goes to cache copying and window repacking, 30\,ms to masked attention on a slow kernel, and 30\,ms to fragmented element-wise kernels including repeated fp32 to bf16 weight casts on every call. Five computation-preserving optimizations lower latency to 32\,ms. Linear weights are stored persistently in bf16 while keeping the residual stream in fp32. Each window maintains a preallocated ring-buffer KV cache that applies Rotary Position Embedding (RoPE) once and writes new latents in place without concatenation. Window partitioning and merging collapse into single index gathers fused through \texttt{torch.compile} with normalization and RoPE. Block-masked FlexAttention, which takes 6\,ms in every layer, is replaced by FlashAttention-4's variable-length interface~\cite{zadouri2026flashattention4} over roughly 512 queries and 1,541 keys in each window, removing padding tokens and hiding empty startup cache slots via \texttt{seqused\_k} without masks. Because every chunk shares fixed tensor shapes, capturing the entire chunk as a CUDA graph removes Python and kernel launch overhead and trims latent chunk decode latency from 37\,ms to 32\,ms.

\paragraph{Kernel synthesis with KDA.}
We handed the 32\,ms implementation to Kernel Design Agents (KDA)~\cite{nvidia2026kernel} and Humanize~\cite{humanize2026humanize}, running Claude Code with Opus~5.5 on one GB200 node for 2.5 hours under an automated correctness and latency contract. The agent appended the five global tokens directly to token rows so every linear projection runs once, fused QK-norm, RoPE, and KV-cache updates into a single Triton kernel following QKV General Matrix Multiply (GEMM), implemented global-token attention as a split-K Triton kernel, fused residual addition with RMSNorm and SwiGLU into the up-projection GEMM via \texttt{quack}, computed the fp32 output head through one bf16 tensor-core GEMM over a high and low split, and moved stream state onto the GPU so a single CUDA graph serves every chunk. Latency drops from 32\,ms to 23.8\,ms, with matrix multiplications accounting for roughly 14\,ms. Both optimized versions match naive PyTorch to between 64 and 71\,dB PSNR, bounded solely by bf16 rounding precision.

\subsection{Agent-in-the-Loop Synthesis Protocol and Pipeline Integration}
\label{sec:vae-agent}

Rather than crafting the streaming decoder manually, we built it through an automated Claude Code loop (\cref{fig:vae-loop}) governed by one objective and four fixed constraints requiring strict causality, two latent frames on each call, under 50\,ms latency at 720p, and initialization from released H3 VAE weights. On each iteration, the agent proposed a modification, implemented it, and ran a fixed verification suite checking reference parity, future-latent causality, frame brightness at block starts, clock invariance, latency, PSNR, LPIPS, and high-frequency detail so measured numbers decided every keep, revert, or stop action. A working causal decoder ran inside the streaming pipeline within roughly three hours, before full distillation and KDA kernel synthesis brought decode latency down to 23.8\,ms.

In deployment, Fast Causal H3 VAE swaps in strictly for the video decoder while keeping the TAE reference encoder and two-step DiT unchanged (\cref{tab:vae}, \cref{fig:vae-steps,fig:vae-latency}). Its interface ingests one latent frame at a time, buffering the first of each pair and decoding both upon arrival of the second. Running inside the eight-GPU streaming loop at $768\times1344$ resolution, the 32\,ms build prior to KDA decodes two latent frames in 36.8 to 37.3\,ms alongside 264 to 329\,ms DiT rounds while holding opening-frame brightness within two gray levels of the full offline decoder.

%% file: sections/inference.tex
\section{Inference Acceleration and Real-Time Deployment}
\label{sec:inference}

\begin{figure}[t]
\centering
\includegraphics[width=\linewidth]{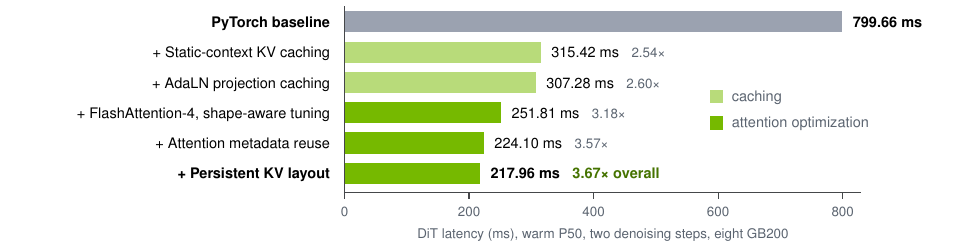}
\caption{\textbf{Cumulative two-NFE DiT latency ablation on eight GB200 GPUs.} Warm P50 latency of the 50-layer DiT for two function evaluations (NFE\,=\,2), with the optimized streaming reference encoder and causal VAE decoder held fixed across all stages. Gray numbers give the cumulative speedup over the PyTorch baseline, reaching 3.67$\times$ with all five optimizations.}
\label{fig:ablation}
\end{figure}

The complete inference stack of \ours executes on Sol-Engine~\cite{li2026sol}, our automated full-stack acceleration framework for video generation. Sol-H3~\cite{li2026solh3} applies Sol-Engine to MiniMax-H3 clip generation, whereas the streaming renderer must return every chunk before the next one is due. Satisfying the real-time deadline in \cref{eq:realtime} requires removing redundant computation and synchronization overhead across every streaming chunk. Starting from a native PyTorch baseline on eight NVIDIA GB200 GPUs, five complementary optimizations cut two-step DiT latency from 799.66\,ms to 217.96\,ms, yielding a 3.67$\times$ cumulative speedup across the five Sol-Engine acceleration stages detailed in \cref{fig:ablation}.

\paragraph{Eight-GPU Ulysses context parallelism.}
Each GPU keeps a full resident copy of the DiT weights so no weight transfers occur during inference. We shard each streaming step's token sequence across eight GPUs with Ulysses context parallelism~\cite{jacobs2024system}, running feed-forward layers locally while all-to-all exchanges regroup attention heads.

\paragraph{Static-context KV caching.}
Following the asymmetric prefix mask in \cref{sec:context}, each streaming window separates into an invariant static context containing text and image conditioning features, the opening reference image, and sink tokens, together with a moving dynamic context covering recent history and the current chunk. Static-context keys and values are computed once for each denoising timestep and stored directly in dedicated request cache banks, avoiding generic cache merging. Recomputing only dynamic tokens across attention and feed-forward layers cuts DiT latency from 799.66\,ms to 315.42\,ms, achieving a 2.54$\times$ speedup over the uncached baseline from this single optimization.

\paragraph{AdaLN projection caching.}
Every DiT block injects conditioning signals via AdaLN projections that produce shift, scale, and gate modulation parameters for block activations. Because session conditioning remains fixed and the two-step denoising schedule repeats on every chunk, those projections stay identical across chunks. Caching these projected modulation tensors removes repeated layer projections from the critical path and reaches 307.28\,ms.

\paragraph{Three-level attention optimization.}
Under eight-way sequence sharding, local feed-forward layers scale smoothly while multi-head attention dominates step latency through compute, cross-GPU communication, and memory movement. We optimize attention at three levels. Under shape-aware kernel tuning, Blackwell-optimized FlashAttention-4~\cite{zadouri2026flashattention4} targets our exact streaming query and key-value shapes with a key-value split count of 1 since each GPU holds a small head shard, cutting DiT latency from 307.28\,ms to 251.81\,ms. Next, layers sharing identical sequence structure build structural attention metadata such as sequence lengths, cumulative offsets, and maximum lengths once for each forward pass and reuse it across blocks, removing repeated host synchronization and lowering latency to 224.10\,ms. Storing cached keys and values in persistent layer buffers laid out directly for the attention kernel writes static context once and updates dynamic slices in place, removing allocation and repacking overhead to reach 217.96\,ms.

\paragraph{Real-time stage budget.}
Warm stage timings across the pipeline comprise 16.67\,ms for semantic reference encoding on $832\times480$ inputs, 217.96\,ms for two-step DiT rendering at $1344\times768$ and 24\,fps including GPU communication, and 23.8\,ms for causal VAE decoding of two latent frames at 720p from the KDA update. Although these stage medians are measured independently rather than summed into one end-to-end trace, every stage fits comfortably inside the 333\,ms playback budget of an eight-frame chunk at 24\,fps for interactive play.

%% file: sections/results.tex
\section{Qualitative Evaluation and Controllability Analysis}
\label{sec:results}

We evaluate the deployed two-step \ours renderer qualitatively on continuous one-minute racing drives to examine temporal stability over extended rollouts, geometric adherence to semantic inputs, appearance decoupling, and multi-agent visual consistency. Across every test drive, the renderer observes only the flat 13-class semantic stream, the static opening reference image, and the session prompt, with zero access to the engine's native RGB render.

\subsection{Multi-Scene Minute-Long Generalization}
\label{sec:results-20}

\begin{figure}[t]
\centering
\includegraphics[width=\linewidth]{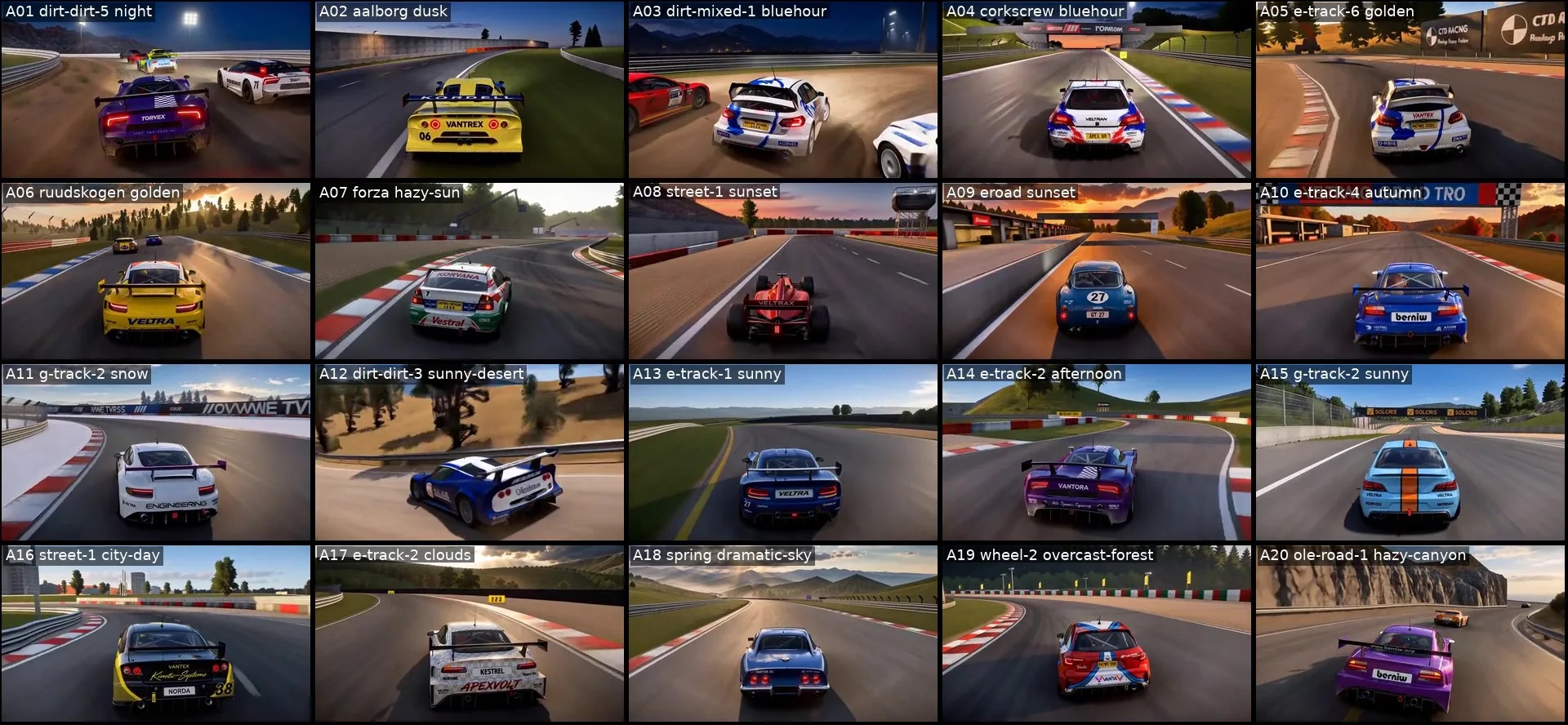}
\caption{\textbf{Multi-scene one-minute streaming generalization.} Representative frames from 20 continuous one-minute drives synthesized by one two-step \ours model from semantic streams and static opening conditions (\href{\videourl/showcase-20-drives.mp4}{showcase video}).}
\label{fig:showcase}
\end{figure}

\cref{fig:showcase} shows representative frames from 20 continuous one-minute drives rendered by one deployed \ours model across distinct circuits, lighting regimes, and vehicle liveries. Despite operating in two denoising steps for every chunk over its own autoregressive history, the renderer preserves sharp track textures, coherent lighting, and consistent car appearance across full one-minute rollouts without resetting or re-anchoring to ground-truth frames.

\subsection{Semantic Alignment and Multi-Instance Appearance Persistence}
\label{sec:results-pairs}

\begin{figure}[t]
\centering
\includegraphics[width=\linewidth]{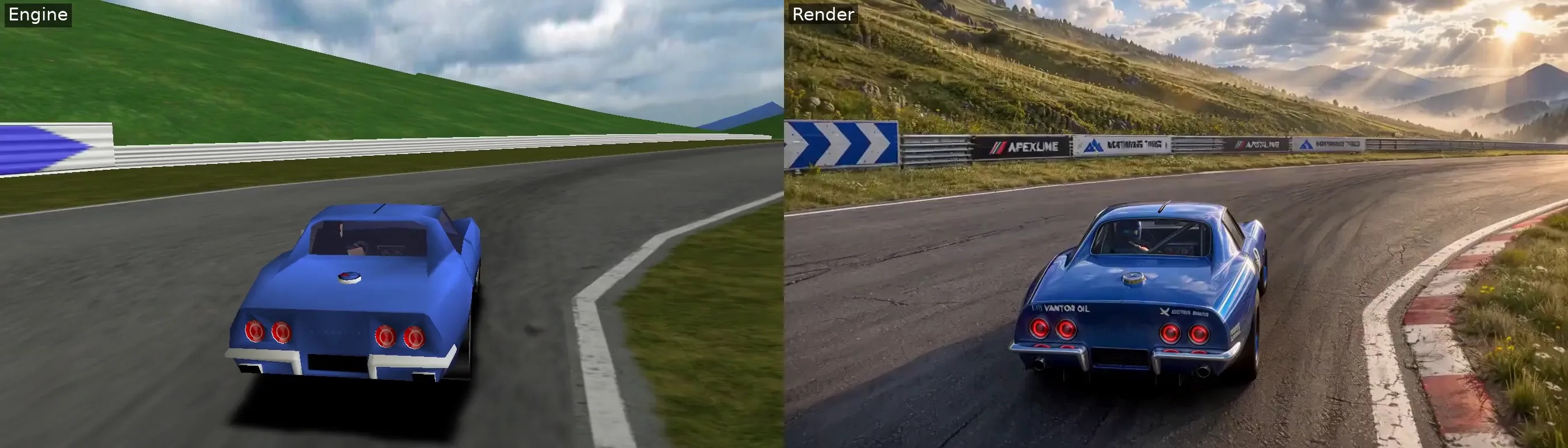}\\[3pt]
\includegraphics[width=\linewidth]{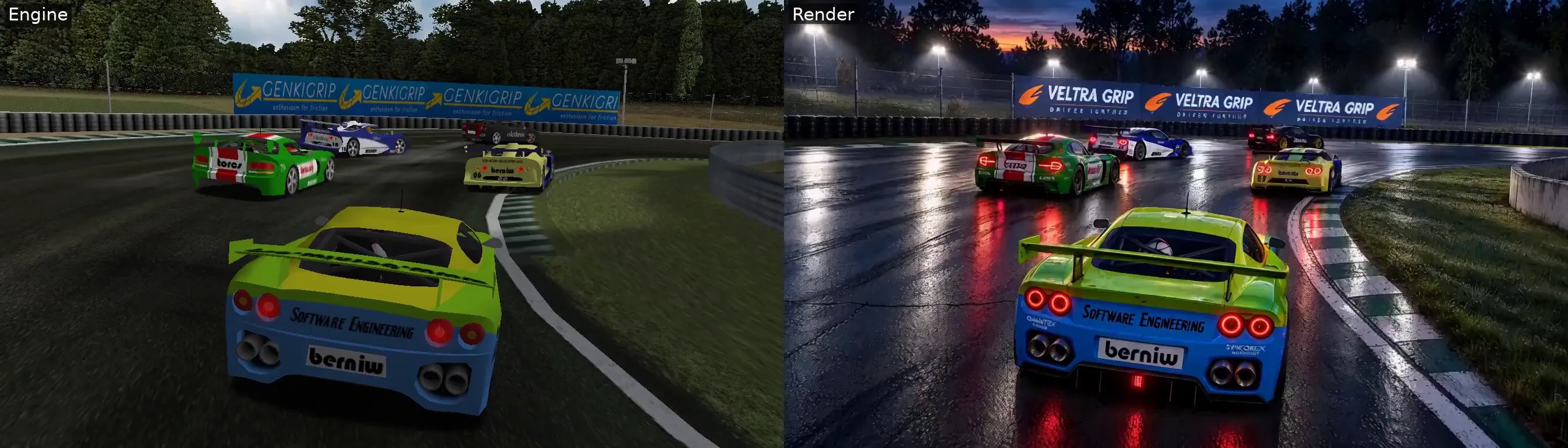}
\caption{\textbf{Unseen engine render and real-time \ours output.} Top shows a single-car Spring drive testing track and camera adherence (\href{\videourl/engine-vs-render-single-car.mp4}{video}), while bottom shows five rivals on Brondehach at blue hour testing livery persistence (\href{\videourl/engine-vs-render-multi-car.mp4}{video}).}
\label{fig:engine-vs-render}
\end{figure}

To inspect structural adherence against underlying game state, \cref{fig:engine-vs-render} compares unseen native engine views with real-time \ours outputs across two complementary continuous one-minute racing drives.

\paragraph{Single-vehicle track and camera alignment.}
On the Spring circuit under an overcast dramatic sky (\cref{fig:engine-vs-render}, top), no rival vehicles appear throughout the full minute. Comparing the unseen engine view and diffusion output confirms that the streaming renderer follows track curvature, curb edges, elevation changes, and chase-camera dynamics accurately while preserving the materials, lighting, and car livery established by the opening reference image.

\paragraph{Multi-rival identity persistence under shared semantics.}
On the Brondehach circuit at blue hour (\cref{fig:engine-vs-render}, bottom), the player races against five rival cars with at least one rival remaining visible across the entire minute. Because the 13-class semantic stream assigns every rival vehicle the same flat color, it conveys each rival's outline and trajectory without specifying instance identity. The renderer therefore carries distinct rival liveries forward strictly through the opening reference image, prompt, and its own sink and recent history as rivals weave past the player.

%% file: sections/limitations.tex
\section{Limitations and Conclusion}
\label{sec:limitations}

\subsection{Limitations and Future Work}
\label{sec:limits}

\paragraph{Single-domain specialization.}
Every model in this report is trained and evaluated on a racing scenario observed from a chase camera. Although the semantic-map interface imposes no racing-specific structure and can accept flat class streams from any game engine, extending \ours to broader game genres, varied camera viewpoints, and indoor or open-world environments while quantifying domain adaptation data requirements remains future work.

\paragraph{Serving footprint and model compression.}
Our deployed system currently executes the full MiniMax-H3 DiT across eight NVIDIA GB200 GPUs to achieve real-time rendering speed. Compressing the diffusion backbone through architectural pruning, distillation into smaller student models, and low-bit quantization toward single-GPU consumer deployment while raising visual sharpness and temporal fidelity is an active direction of ongoing research.

\paragraph{Class-level semantic ambiguity.}
Flat class maps cleanly isolate geometry from appearance, though coloring all instances of a shared category identically leaves multi-instance disambiguation, such as tracking several rival vehicles, entirely to visual history and text context. Extending the interface with lightweight instance identifiers or auxiliary geometric channels where needed offers a natural path toward stronger multi-object identity stability.

\subsection{Conclusion}
\label{sec:conclusion}

We presented \ours, a real-time interactive rendering framework that decouples deterministic world simulation in a code game engine from photorealistic video synthesis in a streaming diffusion model across a flat semantic-map interface. Combining windowed sink-and-history streaming, Resampling Forcing, three-branch structure guidance fitting, and two-step streaming DMD with short-span timeline critics enables continuous photorealistic rendering in two denoising steps for every chunk. Together with an agent-synthesized Fast Causal H3 VAE and an eight-GPU Sol-Engine serving stack, \ours demonstrates that explicit code engines and real-time streaming video diffusion operate jointly as a controllable, restylable, responsive interactive visual rendering system.